\documentclass[letterpaper]{article} 
\usepackage{aaai2027}  
\copyrighttext{Authors' accepted version. Accepted at IAAI-27 (Deployment Insights track); to appear in the Proceedings of AAAI-27.}
\usepackage[hyphens]{url}  
\usepackage{graphicx} 
\usepackage{natbib}  
\usepackage{caption} 
\usepackage{booktabs}
\usepackage{array}
\usepackage{amsmath}
\usepackage{amssymb}

\graphicspath{{figures/}}

\newcommand{\Jmt}{\mathcal{J}_{m,t}}  
\newcommand{\mnf}{\textsc{mnf}}
\newcommand{\pct}{\mathrm{pct}}
\newcommand{\arxivid}[1]{arXiv:#1}

\title{Reference Contamination in Time-Series Anomaly Detection:\\
Lessons from a 28{,}700-Meter Water Utility Deployment}
\author{
    Ebenezer Tarubinga\textsuperscript{\rm 1},
    Young-Shin Kim\textsuperscript{\rm 1,\rm 2},
    Blessing James Siwonde\textsuperscript{\rm 1}
}
\affiliations{
    \textsuperscript{\rm 1}AI Team, R\&D Lab, Gractor, Seoul, Republic of Korea\\
    \textsuperscript{\rm 2}Department of IT Policy and Management, Soongsil University, Seoul, Republic of Korea\\
    eben@gractor.com, suez01@gractor.com, bsiwonde@gractor.com
}

\begin{document}
\maketitle

\begin{abstract}
Many anomaly detectors judge a reading against the same entity's recent history.
When a fault persists, that history fills with the fault and the contrast disappears.
We measured this reference contamination in a service that ranks household water meters
for inspection in Anyang, South Korea. Of the 4{,}722 meters flagged by our night-flow
rules, 82.3\% already showed a standing condition. In a controlled experiment, injecting a
standing leak into 12.5\% of the per-meter forecaster's history drove its area under the
receiver operating characteristic curve (AUROC) to 0.274, below chance. At 25\%
contamination it scored 0.500. A rule that compares persistent night flow among
similar meters reached 0.956 AUROC on injected standing conditions. On injected new
faults, a supervised classifier outperformed the per-meter forecaster by 0.098 AUROC.
On 515 labeled public series, a level score referenced to a clean prefix outperformed
a normalized residual in the longest-duration band. We added a persistent night-flow
ranking alongside the combined inspection ranking. Only 17 meters appeared in both top-100 lists. In an exploratory comparison
with later meter replacements, the night-flow and combined rankings had hazard ratios
of 1.79 and 1.68, respectively.

\end{abstract}

\begin{figure*}[t]
\centering
\includegraphics[width=\textwidth]{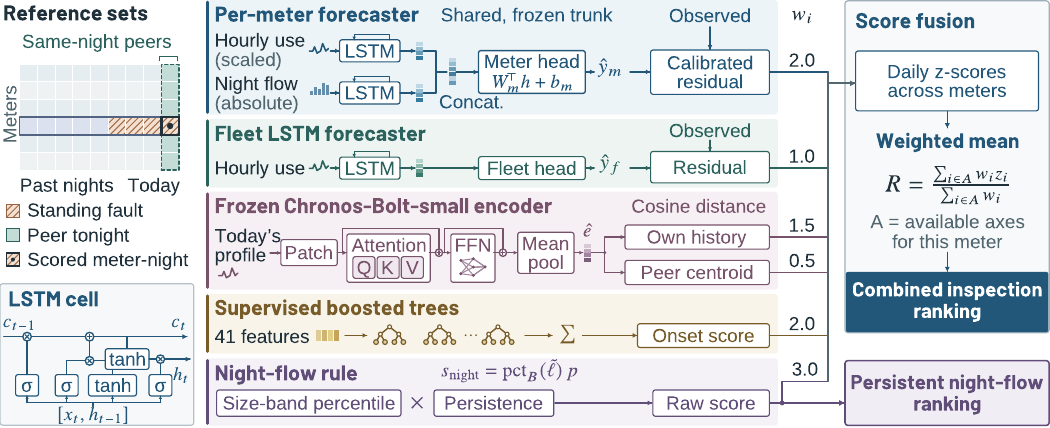}
\caption{A standing fault can fill a meter's history (hatched cells) while its night flow still stands out among same-night peers (outlined column). The LSTMs forecast from prior days. The two top-100 inspection rankings shared only 17 meters.}
\label{fig:arch}
\end{figure*}

\section{Introduction}\label{sec:intro}

Two inspectors in Anyang, South Korea, can visit about 100 of the city's 28{,}715 hourly reporting water meters each week. Our company's fixed-threshold engine flagged a median of 101 meters nightly at grade three or above, from a median of 24{,}518 scored over 90 nights. To prioritize visits, we deployed a nightly service (Table~\ref{tab:changed}). It ranked a median of 23{,}041 meters over 238 consecutive dates. The full batch on 19 August 2026 took 19 minutes 30 seconds.
\begin{table}[t]
\centering\small
\setlength{\tabcolsep}{2pt}
\begin{tabular*}{\columnwidth}{@{}l@{\extracolsep{\fill}}rr@{}}
\toprule
\textbf{Inspection lists} & \textbf{Rule engine} & \textbf{Ranking service}\\
\midrule
Output & Threshold flags & Ranked lists\\
Meters per date & 101 flagged & 23{,}041 ranked\\
Replacement HR & 1.21 & 1.79 night flow\\
 & & 1.68 combined\\
\midrule
\textbf{Injected leaks} & \textbf{Boolean rule} & \textbf{Night-flow score}\\
\midrule
False-positive rate & 13\% & Adjustable\\
Recall at 5\% FPR & N/A & 81.4\%\\
Recall at 0.5\% FPR & N/A & 48.6\%\\
Median delay (days) & 35 & \textbf{33}\\
False alarms & 3.8\% & \textbf{2.9\%}\\
\bottomrule
\end{tabular*}
\caption{Ranked lists give inspectors an adjustable threshold. Daily meter counts
are medians over 90 dates for the rule engine and 238 for the service. HR is the
replacement hazard ratio. The boolean rule has one false-positive rate (FPR).
Delay is among detected injections. False alarms are untreated meters ever reaching the top
1\% or triggering the boolean rule.}
\label{tab:changed}
\end{table}

A valve leaking 10\,L/h loses 240 liters a day. At onset the leak stands out against the meter's recent history. After 30 nights it occupies the entire 30-night reference. We call the fraction already affected \emph{reference contamination}, $\gamma$. Such a standing condition can still stand out among peers (Fig.~\ref{fig:arch}).

Over the 45 nights to 19 August 2026, our night-flow rules flagged 4{,}722 meters.
Against each meter's earlier record, 82.3\% already showed the condition, 9.9\% were new
or worsening, 6.4\% could not be dated and 1.4\% were contradicted by the longer record.
We added a separate ranking for persistent night flow. Only 17 meters appeared in
both top-100 lists.

\paragraph{Contributions.} We define reference contamination and test when it inverts
a forecaster's ranking (sections~\ref{sec:problem} and~\ref{subsec:gamma}). We compare
detectors on standing and new faults, using injected faults, public series and later
meter replacements. We report the alternatives that failed because they explain the
deployment decisions \citep{azure2024,small2024}, and give a five-step procedure for
choosing a reference (section~\ref{sec:lessons}).

\section{Related Work}\label{sec:related}

\paragraph{Detectors that use an entity's own past.} Most deployed detectors
compare each observation with a learned model of normal behavior: a reconstruction error \citep{sakurada2014}, a one-class boundary
\citep{scholkopf2001,ruff2018}, a forecast error, or a distance in a learned
representation \citep{xu2023dif,wu2023}. Change-point methods let the reference move with
the process \citep{liu2023,apostol2021,glomb2023}, and robust deep methods infer which
training points are anomalous while fitting, so that a contaminated training set does not
teach the model the anomaly \citep{qiu2022,ruff2018}. In semi-supervised segmentation, related approaches weight pseudo-labels by confidence or weight their losses by uncertainty \citep{cwbass2025,farcluss2027}.
Closest to our setting, MemStream guards a streaming detector's memory against poisoning
by anomalous inputs \citep{bhatia2022}; peer-group analysis flags an account that departs
from similar accounts and notes that fraud can contaminate the peers \citep{weston2008};
COSMO monitors each vehicle against a fleet consensus \citep{rognvaldsson2018}; and trend
outliers form a category of their own \citep{lai2021}. We measure the limiting case, where
a persistent fault fills the entire reference.

\paragraph{Time-series foundation models.} Pretrained encoders and forecasters
\citep{chronos2024,moment2024,timesfm2024,moirai2024,timemoe2025,tspulse2025,%
dada2025,ratfm2025,cheng2025} inherit whatever reference they are given and often fail to
beat simple moving-window baselines \citep{oneliners2026,shyalika2024,sarfraz2024}. We test several references with one encoder.

\paragraph{Evaluation, fault injection and night flow.} Benchmark composition changes
detector rankings \citep{adbench2022,liu2024,wu2023}, and point adjustment can give random
scores a competitive F1 \citep{kim2022,bhattacharya2024,pate2024,wagner2025,lyu2026}.
Hydraulic benchmarks simulate network faults \citep{vrachimis2022}. We inject faults into household readings
\citep{ncad2022,couta2024,cutaddpaste2024,modelsel2023,genias2025} with constants tied to
field measurements \citep{schwaller2015,amoatey2022,iso4064}. Minimum night flow measures
loss in district metered areas \citep{rajan2025,farah2017,jun2024,chatterjee2026,beygi2024};
we apply it to single household meters.

\section{Problem Formulation}\label{sec:problem}

\subsection{Data and Night-Flow Features}\label{subsec:physics}

Each meter reports its cumulative register, a lifetime counter, every hour. For each meter
and day the service receives 24 hourly register values, static metadata and the
platform's existing alert grades. Hourly use is the register's first difference $\delta$,
taken after a repair pass that removes decreases. A day is \emph{judgeable}, or usable for scoring, when the meter reported hourly
and the day is neither a Korean lunar holiday nor one of 30 masked freeze-burst dates.

Leaks show most clearly at night, when legitimate use is lowest. The night window
$\mathcal{V}$ covers 01:00 to 05:00, the four hourly increments ending at 02:00 to 05:00,
when demand bottoms out at 12 to 16\,L/h; on 29 July 2026 it replaced an
eight-hour window that reached into the evening peak. The minimum night flow
$\mnf_{m,t}=\min_{t'\in\mathcal{V}}\delta_{m,t,t'}$ ignores a single overnight fill. It is
exactly zero on 71.1\% of judgeable, active meter-days and exceeds $\theta=2$\,L/h on
25.9\%. From the latest $W=45$ fleet dates, we take the active, judgeable days
$\Jmt$ for meter $m$ and require at least 15. The \emph{persistence} $p$ is the share
of these days above $\theta$. The \emph{level} $\ell$ is the median minimum night
flow on those days that clear $\theta$, or zero if none do.
\begin{align}
  p_{m,t} &= \frac{1}{|\Jmt|}\sum_{\tau\in\Jmt}
             \mathbf{1}\!\left[\mnf_{m,\tau}>\theta\right],
  \label{eq:persist}\\
  \ell_{m,t} &= \operatorname{median}
             \{\mnf_{m,\tau}:\tau\in\Jmt,\ \mnf_{m,\tau}>\theta\}.
  \label{eq:level}
\end{align}
For register resolution $\kappa_m$, the scaled level is $\tilde\ell_{m,t}=\log(1+\ell_{m,t}/\kappa_m)$.

\subsection{Reference Contamination}\label{subsec:contamination}

A detector scores $x_{m,t}$ by its contrast $\Delta(x_{m,t};R(m,t))$ with a reference set $R$. Let $A(n,\tau)$ indicate a fault in meter $n$ on day $\tau$. Its prevalence in the reference is
\begin{equation}
  \gamma(m,t)=\frac{\left|\{(n,\tau)\in R(m,t):A(n,\tau)\}\right|}{\left|R(m,t)\right|}.
  \label{eq:gamma}
\end{equation}
A persistent fault fills a meter's trailing reference. In the 30-night valve example, $\gamma=0$ at onset, $0.33$ after ten nights and $1$ after thirty. For same-night peers, $\gamma$ is the fraction of peers affected. PixCon likewise controls reference membership by admitting correctly classified labeled pixels to its contrastive bank \citep{pixcon2026}.

\section{Deployed System}\label{sec:system}

Each detector and its reference define a scoring \emph{axis}. Fault age is unknown at scoring time. We rank each meter on its available axes and, where sufficient night-flow history exists, also on \texttt{rule\_nightflow} alone (Fig.~\ref{fig:arch}).

\subsection{Detectors}\label{subsec:axes}

The continuous night-flow axis, \texttt{rule\_nightflow}, combines the normalized level's percentile in size band $B$ with its persistence,
\begin{equation}
  s_{\textsf{night}}(m,t)=
    \underbrace{\pct_{B}\!\left(\tilde\ell_{m,t}\right)}_{\text{how high a floor}}
    \times\underbrace{\vphantom{\pct_{B}}p_{m,t}}_{\text{on how many nights}} .
  \label{eq:nightstate}
\end{equation}
We compute each date’s percentiles using only readings available that day. We train \texttt{gbm\_physics} on injected new faults, splitting by meter. Its 41 inputs include current and historical night flow, static attributes and the size-band percentile.

We train the shared \texttt{lstm\_permeter} trunk $f_\phi$ to forecast judgeable windows, then freeze it. The 27{,}533 calibrated meters have individual linear heads $(W_m,b_m)$ and calibration $(\mu_m,\sigma_m)$. The hourly context $c$ spans the previous three usable days, normalized by its mean $\mu_c$ and scale $\sigma_c$. Channel $q$ gives minimum night flow in register ticks over up to 28 prior usable days. For today's 24 hourly increments $a$,
\begin{align}
  r_{m,t} &= \tfrac{1}{24}\big\lVert (W_m^{\!\top} f_\phi(\tilde c,q)+b_m)
             \odot\sigma_c+\mu_c-a\big\rVert_1,\nonumber\\
  d_{\textsf{lstm}}(m,t) &= (r_{m,t}-\mu_m)\,/\,\sigma_m .
  \label{eq:permeter}
\end{align}
The fleet LSTM uses hourly inputs alone. Frozen Chronos-Bolt-small embeddings \citep{chronos2024} are scored against the meter's 30-day history (\texttt{chronos\_self}) and its same-day peer centroid by size band and area (\texttt{chronos\_peer}). Fleet rarity and same-weekday history have zero weight.

\subsection{Score Fusion and Ranked Lists}\label{subsec:deploy}

Figure~\ref{fig:arch} gives the daily weighted mean over each meter's available $z$-scores and the weights adopted on 20 August. Across the 32 dates ending 19 August, median per-meter LSTM coverage was 59.9\%. Unclipped scores distinguish 50$\sigma$ from 6$\sigma$. A separate grade from 0 to 4 records agreement across axes \citep{mars2024}.

We replayed the 20 August weights on ten earlier dates. Own-history Chronos carried 15\% of the weight and supplied 34\% of the absolute score contributions in the top 100. The classifier carried 20\% and supplied 5\% (median contributions across dates). Removing the own-history score left a median of 45 of the original 100 meters. We kept that score for new faults (AUROC .712) and ranked persistent night flow separately.

\subsection{Contamination in a Calibrated Forecaster}\label{sec:contamination}

The per-meter forecaster uses three references, which a standing fault fills at different
rates. Each meter has up to 50 judgeable windows: the newest is scored, the $K=8$ before
it set the calibration $(\mu_m,\sigma_m)$, and at most 41 fit the head, so the available
history $H$ averages 47.8 windows (the 45-day $W$ counts days, not windows). With $F_m$
the meter's $H$ windows and $C_m$ the newest $K$, the head is fitted on
$F_m\setminus C_m$ and the normalizing moments $(\mu_c,\sigma_c)$ come from the three-day
context $c$ alone. Evaluating Eq.~\ref{eq:gamma} on each set gives
\begin{equation}
  \gamma_\mathrm{hist}=\gamma(F_m),\quad
  \gamma_\mathrm{cal}=\gamma(C_m),\quad
  \gamma_\mathrm{ctx}=\gamma(c).
  \label{eq:three}
\end{equation}
A standing fault fills the newest windows first, so, ignoring integer rounding,
\begin{equation}
  \gamma_\mathrm{ctx}\;\ge\;\gamma_\mathrm{cal}=\min\!\left(1,\;
  \gamma_\mathrm{hist}\,H/K\right)\;\ge\;\gamma_\mathrm{hist}.
  \label{eq:order}
\end{equation}
A head fitted on faulty windows can learn the elevated flow. Greater context variability can compress differences in the normalized input. Equation~\ref{eq:permeter} measures forecast error in physical units. Calibration is fully contaminated at
about
\begin{equation}
  \gamma^{\ast}_\mathrm{hist}=K/H\simeq8/47.8\simeq0.167.
  \label{eq:cross}
\end{equation}
Before calibration fills, the faulty windows can raise $\mu_m$ while the head is
still fitted on clean windows. Faulty meters can then score below controls. As the fault
spreads into the fitting windows, the head learns the elevated flow. We test the
predicted inversion and subsequent loss of discrimination in section~\ref{subsec:gamma}.

\section{Experimental Setup}\label{sec:evidence}

We use faults injected into real readings, labeled public series, the rule engine's
grades and the utility's meter replacements. We score injected new faults by meter-day and standing faults by meter. The public experiment scores individual time points without point
adjustment. A uniform random score provides a benchmark control.

\paragraph{Injected faults.} Hydraulic benchmarks do not model household registers, so we
inject faults into repaired real readings, which gives labels independent of the rule
engine and of our scores. Six new-fault archetypes change one day, one of them a
decay-to-zero device fault; two standing archetypes raise the night floor on \emph{every} day of the
injected period. Both benchmarks pick one of four severity bands uniformly at random, then
a rate uniformly within it; the realism audit below instead matches the flagged fleet's
severities. The smallest (micro) band, 2 to 20\,L/h, matters most: it starts at $\theta$, and it
is where the flagged fleet lives. For a 15\,mm meter of class R80 the whole band lies
below $Q_1=31$\,L/h, the ISO 4064 minimum flow below which the standard bounds no meter
error \citep{iso4064}; at class R160 $Q_1$ is 16\,L/h, so the top of the band lies above
it. A multi\kern0pt jet meter's 7.8\,L/h starting flow \citep{pietrosanto2021} may also hide the
band's low end.

\paragraph{Metrics and controls.} We report AUROC and recall at false-positive budgets of
5\%, for comparability, and 0.5\%, roughly this utility's capacity: two inspectors cover
about a hundred meters a week against 23{,}041 scored, so a 5\% list is eleven weeks of
work. For rule-flagged conditions we match controls by meter size. We randomize injections, split classifier data by meter and bootstrap AUROCs by meter.

\paragraph{Auditing the injector.} A classifier trained to tell real flagged windows from
synthetic ones \citep{yoon2019} separates them at
AUROC 0.923 with every realism correction on, but also at 0.9999 with \emph{no
injection at all}: the night-flow rules chose the real class on the very quantities the
classifier reads, so this test cannot judge realism. A detector trained on flagged and ordinary meters accepted 99.96\% of injections and 100\% of held-out flagged windows at 5\% false positives on held-out controls.

\section{Results}\label{sec:regimes}

\begin{table}[!t]
\centering\small
\setlength{\tabcolsep}{2pt}
\begin{tabular*}{\columnwidth}{@{}l@{\extracolsep{\fill}}rrr@{}}
\toprule
 & & \multicolumn{2}{c}{Recall at FPR cap}\\
\cmidrule(l){3-4}
Detector & AUROC (95\% CI) & 5\% & 0.5\%\\
\midrule
\multicolumn{4}{@{}l}{\emph{Injected standing conditions}}\\
Night-flow rule$^{*}$ & \textbf{.956} (.950--.963) & \textbf{81.4\%} & \textbf{48.6\%}\\
Night-floor residual$^{*}$ & .934 (.925--.943) & 65.7\% & 5.4\%\\
One-class SVM \citeyearpar{scholkopf2001} & .901 (.891--.912) & 66.2\% & 39.0\%\\
Boolean rule$^{*}$ & .878 (.866--.890) & 0.0\% & 0.0\%\\
Per-meter LSTM$^{*}$$^{\dagger}$ & .820 (.804--.835) & 53.7\% & 10.9\%\\
Random control & .494 (.473--.516) & 4.1\% & 0.6\%\\
\midrule
\multicolumn{4}{@{}l}{\emph{Injected new faults}}\\
Fault classifier$^{*}$ & \textbf{.827} (.813--.841) & \textbf{59.5\%} & \textbf{43.6\%}\\
Transformer recon.\ \citeyearpar{tranad2022} & .771 (.754--.787) & 40.3\% & 3.8\%\\
THEMIS + LOF \citeyearpar{lorik2025} & .740 (.723--.757) & 40.2\% & 20.9\%\\
Deep isolation forest \citeyearpar{xu2023dif} & .737 (.720--.754) & 32.9\% & 2.4\%\\
Per-meter LSTM$^{*}$ & .729 (.711--.746) & 40.4\% & 5.5\%\\
Random control & .495 (.476--.515) & 5.7\% & 0.8\%\\
\bottomrule
\end{tabular*}
\caption{The night-flow rule leads on standing injections and the classifier on new faults. The boolean rule's active threshold gives 13\% false positives. Either cap forces zero recall. Intervals use a meter bootstrap on observable injections and untreated controls. $^{*}$Our detectors. $^{\dagger}$Per-meter heads fitted before injection.}
\label{tab:regime}
\end{table}

\begin{figure}[!t]
\centering
\includegraphics[width=\columnwidth]{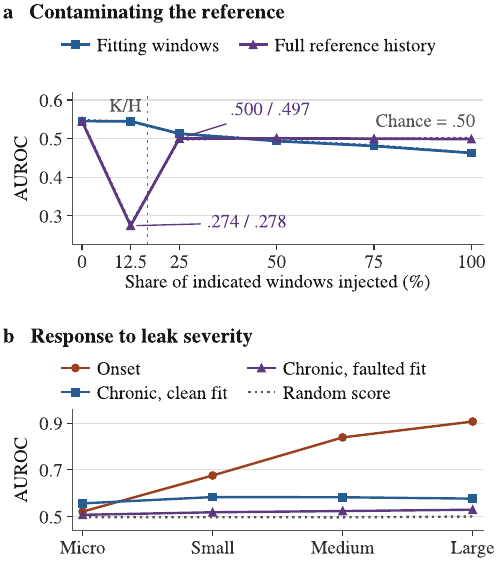}
\caption{Changing the reference inverts the per-meter forecaster's ranking.
(a) Full-history injection falls below chance at 12.5\% and returns to chance at 25\%.
Labels give AUROC for seeds 7 and 43 (solid and dotted). The vertical line marks
where the eight calibration windows are expected to fill. (b) Separate onset and
chronic runs show the response to leak severity.}
\label{fig:flat}
\end{figure}

\subsection{Axis Performance by Reference}\label{subsec:majority}

Against rule-flagged standing conditions, Chronos scored 0.472 AUROC with its own-history reference, 0.600 with peers and 0.467 for its zero-weight same-weekday variant. Both LSTMs had fully contaminated three-day hourly contexts. The per-meter model, with daily night flow and individual calibration, scored 0.479. The hourly-only fleet LSTM reached 0.704. Fusion with the weights used before we added the night-flow ranking scored 0.628, with 3.0 of their 6.4 total on own-past axes. Figure~\ref{fig:flat}a isolates contamination in the forecaster.

\subsection{Standing Conditions}\label{subsec:state}

Our learned night-floor regressor, \texttt{nightfloor\_resid}, built to replace
\texttt{rule\_nightflow}, did worse (Table~\ref{tab:regime}). So did twelve one-class
detectors published from 2000 to 2025
\citep{breunig2000,ramaswamy2000,shyu2003,liu2008,goldstein2012,scholkopf2001,ruff2018,sakurada2014,li2022ecod,xu2023dif,lorik2025,tranad2022},
all scored on identical rows. We implemented the transformer and THEMIS baselines from their published designs. The one-class baselines reused untreated controls for fitting and evaluation in both panels. The rule gains 0.023 AUROC over the learned residual (0.014 to 0.032) and 0.078 over the boolean rule (0.070 to 0.087). At 0.5\% false positives, recall is 48.6\% for the rule and 5.4\% for the learned residual. Both injected standing conditions raise night flow every day, favoring floor features.
On a related construction a classifier using 13 of those features reaches 0.998
and the rule 0.975.

\subsection{Effect of Contamination}\label{subsec:gamma}

We tested the per-meter forecaster on 3{,}000 meters, including 1{,}500 with injected
standing conditions. Keeping the fitting and calibration histories clean raised AUROC from
0.520 to 0.575 on the same scored windows. Under contamination, AUROC changed little
with leak size, from 0.508 on micro leaks (2 to 20\,L/h) to 0.529 on large ones
(250 to 800\,L/h). In the separate onset run it rose from 0.521 to 0.907
(Fig.~\ref{fig:flat}b). With heads fitted before injection, the per-meter LSTM scored .820 on an overnight floor (Table~\ref{tab:regime}).

In Fig.~\ref{fig:flat}a each treated meter keeps the same added flow in its scored window. Below $K/H$, the fault can reach calibration before fitting. In a diagnostic run at $\gamma=.125$, median raw error held steady for injected meters while the median of their calibration means nearly doubled. Controls then tended to outrank them. Once the calibration
windows fill, discrimination returns to chance and stays there through $\gamma=1$.
Injecting fitting windows alone produces a gradual decline from .545 to .463,
within .004 on the second seed.

\subsection{New Faults}\label{subsec:onset}

On 3{,}425 eligible windows from 878 meters that we held out of classifier training,
\texttt{gbm\_physics} outperforms \texttt{lstm\_permeter} by 0.098 AUROC (0.083 to
0.114) and leads the three recent baselines in Table~\ref{tab:regime}. On 2 to
20\,L/h leaks every neural forecaster scores within 0.03 of the random control,
while the classifier scores 0.634. With each of three fault shapes withheld from training
in turn, its AUROC was .967 for an overnight floor, .945 for a slow drip and .849
for a gradual ramp.

\subsection{Public Benchmark Series}\label{sec:public}

\begin{figure}[!t]
\centering
\includegraphics[width=\columnwidth]{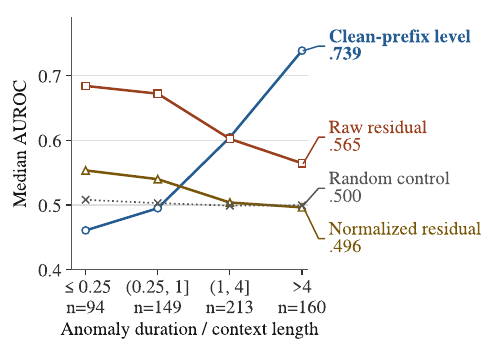}
\caption{Across 515 series from 21 datasets, the clean-prefix level score leads in the longest duration band. The context is 64 samples. Counts give the number of series in each band, and a series can contribute to several bands. End labels give median AUROC.}
\label{fig:public}
\end{figure}

Of 870 TSB-AD-U series from 23 datasets \citep{liu2024}, 177 had an anomaly in the prefix, 31 lacked positives after the context lead-in and 147 lacked ten eligible positives in any duration band. The 515 retained series include one from the SWaT water-treatment testbed. Segment length $L$ relative to context $C$ is a proxy for contamination.

Figure~\ref{fig:public} compares absolute deviations from the trailing mean, with and without scaling by the context standard deviation, a trailing median scored against a fixed prefix, and a random control on the same time points. The median can suppress brief anomalies, so both reference and statistic change. Removing the clean-prefix filter retained 597 series. For $L>4C$ (162 series), median AUROC was .737 for the level score and .496 for the normalized residual.

\begin{table*}[!t]
\centering\small
\setlength{\tabcolsep}{2.5pt}
\begin{tabular*}{\textwidth}{@{}l@{\extracolsep{\fill}}rrrrrl@{}}
\toprule
 & \multicolumn{4}{c}{Earliest eligible cutoff per meter} & \multicolumn{2}{c}{All eligible meter-cutoff pairs}\\
\cmidrule(lr){2-5}\cmidrule(l){6-7}
Group & Replaced / meters & Risk & Exact OR & Log-rank $p$ & HR (95\% CI) & \multicolumn{1}{c}{Hazard ratio}\\
\midrule
Persistent night flow & 14 / 1{,}026 & 1.36\% & 1.96 & .0143 & 1.79 (1.19--2.69) & \begin{picture}(105,0)\linethickness{.5pt}\put(41.54,-3.4){\line(0,1){10.3}}\linethickness{.8pt}\put(50.92,2.1){\line(1,0){43.96}}\put(50.92,.3){\line(0,1){3.6}}\put(94.88,.3){\line(0,1){3.6}}\put(71.45,.65){\rule{2.9pt}{2.9pt}}\end{picture}\\
Combined top 1\% & 11 / 1{,}004 & 1.10\% & 1.30 & .39 & 1.68 (1.15--2.45) & \begin{picture}(105,0)\linethickness{.5pt}\put(41.54,-3.4){\line(0,1){10.3}}\linethickness{.8pt}\put(49.12,2.1){\line(1,0){40.65}}\put(49.12,.3){\line(0,1){3.6}}\put(89.77,.3){\line(0,1){3.6}}\put(67.99,.65){\rule{2.9pt}{2.9pt}}\end{picture}\\
Engine-quiet subgroup & 13 / 1{,}005 & 1.29\% & 1.79 & .0437 & 1.87 (1.28--2.72) & \begin{picture}(105,0)\linethickness{.5pt}\put(41.54,-3.4){\line(0,1){10.3}}\linethickness{.8pt}\put(54.94,2.1){\line(1,0){40.44}}\put(54.94,.3){\line(0,1){3.6}}\put(95.39,.3){\line(0,1){3.6}}\put(73.72,.65){\rule{2.9pt}{2.9pt}}\end{picture}\\
\addlinespace[2pt]
Rule-engine flags & 28 / 2{,}851 & 0.98\% & 1.18 & .424 & 1.21 (0.90--1.63) & \begin{picture}(105,0)\linethickness{.5pt}\put(41.54,-3.4){\line(0,1){10.3}}\linethickness{.8pt}\put(35.62,2.1){\line(1,0){32.29}}\put(35.62,.3){\line(0,1){3.6}}\put(67.91,.3){\line(0,1){3.6}}\put(50.32,.65){\rule{2.9pt}{2.9pt}}\end{picture}\\
Random & 6 / 1{,}001 & 0.60\% & 0.69 & .376 & 0.85 (0.54--1.34) & \begin{picture}(105,0)\linethickness{.5pt}\put(41.54,-3.4){\line(0,1){10.3}}\linethickness{.8pt}\put(8.46,2.1){\line(1,0){48.71}}\put(8.46,.3){\line(0,1){3.6}}\put(57.16,.3){\line(0,1){3.6}}\put(31.36,.65){\rule{2.9pt}{2.9pt}}\end{picture}\\
Random, quiet pool & 8 / 1{,}000 & 0.80\% & 1.06 & .873 & 1.10 (0.72--1.68) & \begin{picture}(105,0)\linethickness{.5pt}\put(41.54,-3.4){\line(0,1){10.3}}\linethickness{.8pt}\put(24.00,2.1){\line(1,0){45.55}}\put(24.00,.3){\line(0,1){3.6}}\put(69.55,.3){\line(0,1){3.6}}\put(45.32,.65){\rule{2.9pt}{2.9pt}}\end{picture}\\
 & & & & & & \begin{picture}(105,9)\put(4.20,1){\makebox(0,0){0.5}}\put(41.54,1){\makebox(0,0){1}}\put(78.87,1){\makebox(0,0){2}}\put(100.71,1){\makebox(0,0){3}}\end{picture}\\
\bottomrule
\end{tabular*}
\caption{Later replacements were more frequent among meters ranked highly by reconstructed night flow or stored combined scores. Each group is compared with the rest of its eligible pool. Counts, risks, exact odds ratios (OR) and log-rank tests use each meter's earliest cutoff. Hazard ratios (HR) use all eligible pairs, clustered by meter. The plot uses a log scale. The engine-quiet subgroup had grade $\leq 1$ throughout the record.}
\label{tab:payoff}
\end{table*}

\section{Deployment Outcomes}\label{sec:payoff}

\paragraph{Association with meter replacements.} We identified replacements by a
downward reset of the lifetime register. Over seven months the utility record contained
1{,}835 replacement-days across 1{,}123 meters. We used these events only for field
follow-up. The records do not link resets to work orders or show whether a ranking
informed a replacement. Meter age was not a covariate, although Korean
meters follow an eight-year statutory replacement cycle.

At each of three monthly cutoffs we ranked meters by how often they had appeared in
the daily top 1\% over the previous 60 days. We used the combined scores stored before the August weight change and reconstructed the night-flow scores. Follow-up for the March, April and
May cutoffs lasted 60, 60 and 59 days, respectively. The combined group matched the
eligible pool's meter-size distribution. The night-flow ranking used its own coverage
pool. Size matching that group gave an HR of 1.94 (1.31 to 2.89). We fixed the endpoint,
cutoffs, size quota and controls before scoring the groups, and selected the rankings
after deployment.

At their earliest eligible cutoff, 14 of 1{,}026 meters in the night-flow group and
11 of 1{,}004 in the combined group were subsequently replaced (Table~\ref{tab:payoff}).
The night-flow group's exact odds ratio was 1.96 (1.04 to 3.40, $p=.0225$).
None of the six distinct-meter log-rank tests survived Bonferroni correction.
Without size matching, two rankings reached clustered odds ratios of 9.63 and 7.38:
large meters were both ranked and replaced more often. Replacements can address device
faults as well as leaks. These associations are exploratory.

\paragraph{Detection delay.} After injection on a known date, the persistent
night-flow score reached the top 1\% in a median of 33 days among detected cases,
compared with 35 days for the boolean rule. False alarms were also less frequent
(Table~\ref{tab:changed}). Both rules use a 45-date window. Widening the list to
the top 5\% cut median delay to 21 days, with 8.8\% of untreated meters ever listed. At the boolean rule's 13\% benchmark rate, a pool of 24{,}518 untreated meters would generate about 3{,}190 alerts in one night, or thirty-two crew-weeks.

\section{Lessons Learned}\label{sec:lessons}

\paragraph{Evaluation lessons.} New-fault benchmarks leave most of the reference clean.
Rule-derived labels pose a different problem. Measuring days of warning before a rule
flag misses false alarms on meters the rule never flags. A related diagnostic in CW-BASS v2 chooses a
pseudo-label filter from held-out teacher reliability \citep{cwbassv22026}. Control selection also changed the result. Restricting the benchmark to clean controls
changed the runner-up in Table~\ref{tab:regime}. Matching on meter size reduced the
combined group's clustered replacement odds ratio from 7.38 to 1.68.

\paragraph{Limitations.}\label{sec:limitations} Operator labels are too few for field
validation, so the accuracy evidence rests on injected faults and public series. Injection
cannot show whether an observed flow was \emph{intended}, and the injector simplifies in
ways that bias the smallest-band and persistence results; its starting-flow gate, for
example, acts on hourly means. The freeze mask, holiday calendar and night window are
Korean, so we cannot show that \texttt{rule\_nightflow} transfers outside Anyang. A long-lag
own-past reference remains untested, because the record is 238 days long and a winter
freeze leaves six weeks unjudgeable.

\paragraph{Check for contamination before choosing a detector.}
\begin{enumerate}
\item Estimate the fault's age $D$ when a crew needs to detect it. For a standing
leak in Anyang, $D$ is measured in weeks.
\item List each detector's reference windows: fitting, calibration and scoring context
(Eq.~\ref{eq:three}). Record the dates they cover.
\item Count the windows in each reference that would already contain the fault. On an
irregular record, use their dates. For a peer reference, estimate how many peers
might share the fault.
\item Test the predicted failure by injecting the fault into both the scored window
and its recent history. In our forecaster the ranking inverted below $K/H$ and was near chance by 25\% full-history
contamination (Fig.~\ref{fig:flat}a).
\item When recent history has absorbed the fault, test a peer reference, an absolute
physical level or a reference kept clean. Compare rankings at the crew's inspection budget.
\end{enumerate}

\section{Conclusion}\label{sec:conclusion}

A new fault can stand out against a meter's recent history. The same fault can
disappear into that history if it lasts for weeks. In Anyang, comparing persistent
night flow among meters of similar size brought a different set of households into
view. We added that ranking alongside the combined inspection list.

\section*{Ethical Statement}

Household water consumption is personal data under Korea's Personal Information Protection
Act and reveals occupancy and routine, so the safeguards sit in the deployment. The service
runs inside the municipality's network on no public address, personal fields are
encrypted, access is role-governed and logged, and the operator explanation service runs on the same network. For the fleet experiments we use register series, device attributes and existing alert grades. We report aggregate results. The system ranks meters rather than acting on households, and inspection
decisions are left to staff. Fleet readings cannot be redistributed.

Two authors are with Gractor, which supplies both the utility's telemetry platform and the
service described here; Young-Shin Kim is with Soongsil University and also with Gractor.
No author is from the utility, nothing was pre-registered, and the ranked groups in
section~\ref{sec:payoff} were chosen after the deployment had produced them.

\section*{Acknowledgments}

We thank the Water and Sewerage Office of Anyang City for helping bring the
meter-ranking service into daily operation. We are especially grateful to the utility
staff who plan and carry out inspections across the city. The city authorized us to
publish and present this case and encouraged us to share its experience using AI in
municipal water management with utilities and researchers worldwide. Gractor conducted
this research independently, drawing on its experience operating the service. We thank
Ebenezer Tarubinga for conceiving and leading this study, from designing the experiments
to analyzing the field results.

\end{document}